# Agent-Driven RTL Optimization Under Constrained Interaction: An Evidence-Audited Study of Candidate Evaluation and Physical-Design Outcomes

Sarthak Bhardwaj

**Abbreviations:** FSM, finite-state machine; PPA, power, performance and area; STA, static timing analysis; WNS, worst negative slack; TNS, total negative slack; BMC, bounded model checking; SBY, SymbiYosys; PDK, process design kit.

## Abstract

We report an exploratory case study of a locally hosted LLM agent (recorded identifier qwen3-6-35b-lm-studio) asked to rewrite a nine-state FSM so that it closes post-route setup timing in a LibreLane/OpenROAD flow on sky130A. Six runs were made under three interaction-budget protocols. The study was designed to ask whether showing post-route PPA measurements to the agent during optimization changes its behavior, but the intended treatment was not established: no post-route measurement appears in archived interaction traces or callable tool outputs, and the archive contains no evidence that such measurements were delivered. We therefore treat visible/hidden as configuration labels and make no causal claim about feedback visibility.

What the evidence does support is a characterization of agent-driven RTL optimization under constrained interaction. The six runs produced 83 checkpoint records, which collapse to 7 unique candidate designs plus one record with no candidate. Three designs completed post-route evaluation; the other four failed evaluation before reaching the flow (three for a wrong module name, one for a Verilator lint error). One further run (reduced budget) wrote no candidate at all. The agents made 77 `finish` calls, and only one run terminated successfully. The three evaluated candidates improved post-route setup WNS over the baseline (−0.1601 ns) to −0.0763, −0.0659 and −0.1207 ns, yet none closed timing, and per-corner setup-violation counts moved from 4 to 3, 6 and 6. Floorplan-level area is unchanged for two candidates, while standard-cell area rises by 0.3–3.3%. Functional evidence is depth-10 bounded model checking run by the agent, not a formal proof. Two evaluated candidates have pre-route records matching the baseline’s cell-type multiset, so part of the observed post-route spread may reflect sensitivity of the physical-design flow rather than the intended RTL change; the archive cannot test this.

The contribution is modest: an audited account of candidate accounting, failure modes and physical-design outcomes for one small design, together with an explicit statement of what the instrumentation did and did not deliver.

## 1. Introduction

LLM agents that edit RTL can be given the same tools an engineer uses at the keyboard: a linter, a simulator, an equivalence checker and a static timing analyzer. The quantity that ultimately matters for timing, however, is determined after placement and routing, and it can differ from what early-stage analysis reports. In this study the baseline has zero setup violations in the agent-callable pre-route analysis and four after place-and-route, all in the three slow-process (ss, 100 °C, 1.60 V) corners. The pre-route analysis also reports 17 hold violations, while the post-route flow reports none and records no inserted hold buffers. These are not like-for-like timing measurements: the Pre and Post flows use different clock-uncertainty and routing-iteration settings (Section 3.2), so the difference cannot be attributed to routing alone.

This observation motivated the original design: give an agent either visible or hidden post-route PPA feedback during optimization, under several interaction budgets, and compare what it does. That design was not realized. No post-route measurements appear in the archived interaction traces or callable tool outputs of any run, and the archive contains no evidence that such measurements were delivered to the agent; the mechanism meant to distinguish the two conditions also left no observable trace (Section 3.4). The study cannot say whether post-route visibility matters.

It can still say a good deal about what an LLM agent does when it must optimize RTL under a small tool-call budget and be judged by a post-route physical-design flow whose measurements do not appear in its archived interaction traces. This paper reports that characterization.

## 1.1 Related work

Work on LLM-based hardware design has largely been organized around benchmarks that ask a model to generate Verilog or RTL from a natural-language description, such as VerilogEval [1] and RTLLM [2]. The present study differs in task and setting: it rewrites an existing module under a physical-design objective, with a tool-using agent and a post-route evaluation flow. It is a case study of one such setting and does not propose or compare against a benchmark.

Beyond generation benchmarks, several systems directly study LLM-assisted RTL optimization. RTLRewriter combines circuit partitioning, multimodal analysis, retrieval of optimization guidance and cost-aware search, while SymRTLO combines LLM rewriting with AST templates, symbolic FSM reasoning and equivalence-oriented validation [7, 8]. These systems target optimization methods and demonstrate structured search or reasoning pipelines; the present work instead audits the lifecycle and evidence of a single agent operating under a constrained tool interface.

More recent tool-integrated approaches make the feedback loop itself central. VeriAgent describes a multi-agent workflow with separate programming, correctness and PPA roles and an evolving memory mechanism [9]. Dr. RTL reports a tool-grounded, multi-agent timing-optimization framework that connects critical-path analysis, RTL rewriting and implementation evaluation [10]. CktEvo extends the setting to repository-level RTL evolution, where PPA depends on cross-file changes and toolchain feedback [11]. Unlike these optimization frameworks, this study does not demonstrate a new optimization method or successful feedback strategy. Its narrower contribution is to inspect what the archived agent actually received, which candidate bytes were evaluated, and how pre-route and post-route outcomes were measured.

On the agent side, SWE-agent [3] argues that the design of the interface between an LLM agent and the computer it works on, including the commands available and the feedback returned, affects task performance in software engineering. That observation motivates attention to what an agent is actually shown. Our central finding, that the archive contains no evidence that intended post-route feedback reached the agent, is a hardware-flow instance of the same concern and rests on six runs.

For physical design, open-source flows built on OpenROAD [4] provide complete RTL-to-layout evaluation, which is what makes post-route metrics available for scoring candidates. It is standard in EDA that estimates produced before routing omit final wire parasitics and repairs; this paper contributes one concrete data point (a baseline with zero pre-route and four post-route setup violations), not a general result.

For verification, bounded model checking [5] searches for counterexamples up to a fixed depth, so a pass at depth $k$ shows only that no counterexample exists within $k$ steps under the stated assumptions. The agent’s `equiv` tool uses SymbiYosys with the `btormc` engine, which belongs to the Btor2/Boolector tool family [6]. We treat its results strictly as bounded evidence (Section 6).

## 1.2 Contributions

The contributions are limited and specific:

- **Candidate accounting.** A vocabulary and run-by-run ledger that separates checkpoint records, unique designs, evaluation failures, evaluated candidates, `finish` calls and successful termination, which differ by up to a factor of 73 in these runs.
- **Physical-design outcomes.** Post-route and pre-route metrics for the baseline and the three candidates that completed evaluation, with the metric definitions needed to read them correctly.
- **Verification evidence.** What the agent-run bounded model checks establish, which candidate bytes they covered, and what they do not establish.
- **A statement of the feedback gap.** Evidence bearing on what the agents were shown, so that the data are not mistaken for a test of the intended treatment.

All numbers were recomputed from the raw artifacts (result files, trajectories, checkpoint records, candidate snapshots, LibreLane `metrics.json` files and SymbiYosys directories). Statements are labelled in the text as observed, derived (computed from observed values) or inferred (interpretation), and the last category is kept narrow.

# 2. Research Questions and Scope

Because the intended contrast was not realized, the questions below are descriptive. Each is answered at the level the evidence allows, with one run per configuration and no statistical inference.

- **RQ1 (candidate lifecycle).** How do checkpoint records, unique candidate designs, evaluation failures, evaluated candidates, `finish` calls and successful termination relate in agent-driven optimization?
- **RQ2 (behavior under budgets).** What did the agent do with full, moderate and reduced interaction budgets? The protocols differ in several parameters at once, so this is a description of six trajectories, not a dose-response study.
- **RQ3 (physical-design outcomes). What post-route PPA did evaluated candidates achieve relative to the baseline, and what can be inferred from the differently configured pre-route analysis available to the agent?**
- **RQ4 (verification).** What functional-equivalence evidence exists for the candidates, and what does it cover?

**Out of scope.** The causal effect of visible versus hidden post-route feedback is not addressed. Statements about the agent’s “strategy” or “reasoning” refer only to what its recorded messages and tool calls show. Generalization beyond one small FSM, one open-weight model and one technology node is not claimed.

# 3. Experimental Setup

## 3.1 Task and baseline

The task, named `fsm`, asks the agent to rewrite a baseline module `fsm` (`suboptimal.v`, 1,680 bytes, SHA-256 `0e7c5ef8b3ab1a17dbaeb6721d7da1cfe8e9764e13e8ac52f729d8d56ff44b16`) into a file `optimized.v` that defines a module named `fsm_optimized`. The baseline is byte-identical in all six workspaces. It implements nine one-hot states (`S_IDLE` through `S_ERROR`) with inputs `start`, `data_in` and an active-low reset `rst_n`, and outputs `data_out` and `done`. The exact task prompt was not archived. The module-name requirement is known only because an agent quoted a harness error that names `fsm_optimized`.

## 3.2 Physical-design flow

Candidates are evaluated with LibreLane (OpenROAD, Yosys) on sky130A with the sky130_fd_sc_hd library. The PDK version directory, recovered from the raw resolved.json, is 8afc8346a57fe1ab7934ba5a6056ea8b43078e71. The clock port is clk with a 3.75 ns period; the Post configuration uses zero clock uncertainty, while the Pre configuration uses 0.25 ns (see below). FP_CORE_UTIL = 25. Yosys 0.62 appears in SymbiYosys logs and Verilator 5.044 in trajectories; OpenROAD and LibreLane versions were not located.

The configuration records `DIE_AREA = [0,0,140,140]` and `CORE_AREA = [20,20,120,120]`, but `FP_SIZING` is `relative`, and the realized baseline die is 62.25 × 72.97 μm. The absolute areas were therefore not applied, and floorplan size scales with synthesized area (Section 5.1).

Two evaluation levels exist. A pre-route flow (through 12-openroad-staprepnr) is what the agent-callable sta tool runs. A post-route flow (55 steps through global and detailed routing, RC extraction and 55-openroad-stapostpnr, over nine process–voltage–temperature corners) is run by the harness on submitted candidates and on the baseline. The baseline post-route metrics.json is byte-identical across all six workspaces, which is consistent with the flow producing the same output for identical baseline input. It does not establish determinism of the flow in general, and sensitivity to netlist perturbations or to repeated runs of a changed netlist was not tested.

The archived resolved.json files show that these two levels do not share the same timing and routing configuration. In the Pre flow, CLOCK_UNCERTAINTY_CONSTRAINT = 0.25 and DRT_OPT_ITERS = 64; in the Post flow, CLOCK_UNCERTAINTY_CONSTRAINT = 0 and DRT_OPT_ITERS = 8. This split is present across the six run workspaces and the candidate evaluation directories examined. The staConfig field in result.json describes the Post flow only; it should not be read as the configuration of the agent-callable Pre analysis. Consequently, the Pre and Post metrics differ in both implementation stage and constraints/flow settings.

## 3.3 Agent and tool surface

Every run used the same model identifier. The tools visible in the trajectories are `bash`, `write`, `iverilog`, `verilator`, `sta` (pre-route STA with a call cap), `equiv`, `skill` and `finish`. `equiv` runs SymbiYosys in bounded-model-checking mode at depth 10 with the `btor btormc` engine (Section 6). `finish` submits the current `optimized.v` for harness evaluation and returns only an acceptance or already-evaluated message.

Each workspace contains a timing-closure skill under `.agents/skills/` (a `SKILL.md` plus six reference files), and four of the six agents (runs 1, 2, 5 and 6) invoked the `skill` tool. This conflicts with `enableSkill: false`, recorded in all six `result.json` files. Either the flag does not control this skill or it was mis-recorded; in both cases skill exposure was uncontrolled or inconsistently recorded, and we do not claim the skill was disabled. The skill text recommends preferring final post-route reports “when available”; no post-route reports appear in the archived traces.

The seven skill files were byte-identical across all six workspaces, so skill-file content did not vary by condition.

## 3.4 Intended versus delivered feedback

| Aspect | Intended | Observed in the archive |
| --- | --- | --- |
| Post-route PPA during optimization | Shown to one group of runs, withheld from the other | No post-route measurement appears in any archived trajectory or callable tool output; no evidence of delivery |
| `sta` tool | Not specified in the archive | Runs the pre-route flow only; identical output schema and `sta/` contents (`config.default.json`, `pnr.sdc`) across the full-budget pair |
| `finish` | Not specified in the archive | Returns acceptance or already-evaluated strings only |
| Objective | Not specified in the archive | Known under both labels: agents state that final acceptance is a full post-route flow judged on timing, WNS, violations, area and power |
| Condition mechanism | A visible/hidden switch | Recorded only as `expConfig.condition`; no implementing code, prompt or payload archived |

Two further observations bear on interpretation. First, in the run labelled visible/moderate (run 5) a harness compile-interface error (`--top-module 'fsm_optimized' was not found`) is quoted by the agent at the start of its second generation, which then renames the module. In the hidden counterpart (run 6) the equivalent failure occurred, but the second generation shows no sign of having received it and later misdiagnoses the problem. This is consistent with checkpoint failure messages having been injected under one label but not the other, but the injected content is not archived, and it is a compile error, not PPA. Second, in run 6 the agent called pre-route reports “post-PnR” because it passed a run directory ending in `/Post`, which produced a nested `.../Post/fsm/Pre` path; the numbers it read were the baseline pre-route values.

No post-route measurements appear in the archived interaction traces or callable tool outputs under either label, and the archive contains no evidence that such measurements were delivered to the agent; the post-route objective, by contrast, was known under both. Any difference between labelled runs is confounded with budget protocol, run-level failures and sampling variation. We keep the recorded labels for traceability only.

## 3.5 Interaction-budget protocols

| Protocol | Recorded caps (turns / steps / STA calls) | Observed behavior |
| --- | --- | --- |
| Full | Not recorded in `result.json` | Both runs ended at about 7,251–7,253 s after one generation; 11 `sta` calls each, the 11th a tool error (consistent with a cap of 10, inferred) |
| Moderate | 2 / 40 / 4 | Generation 0 used exactly 40 steps in both runs; 5 `sta` calls each, the 5th a tool error (consistent with the cap) |
| Reduced | 1 / 10 / 2 | Both runs ended after exactly 10 steps with one `sta` call |

The protocols differ simultaneously in turns, steps and STA calls, and the full-protocol caps are unknown, so they are not an ordered dose-response series. The six runs are one run per protocol-label combination and are not replications of one another. The full-budget runs ended at roughly two hours; whether a wall-clock limit caused this is an inference (Section 4.3).

# 4. Execution and Candidate Lifecycle

## 4.1 The six runs

Runs are numbered 1–6 and carry the recorded `condition` label (V = visible, H = hidden). Full run identifiers are in Appendix A.

| Run | Label | Protocol | Recorded outcome (`success` / `reason`) | Elapsed (s) | Generations / steps | Checkpoint records | `finish` calls | Evaluated candidate |
|---|---|---|---|---|---|---|---|---|
| 1 | V | Full | false / `generation_error_after_acceptance` | 7253.11 | 1 / 125 | 73 | 73 | A |
| 2 | H | Full | false / `generation_error_after_acceptance` | 7250.83 | 1 / 71 | 3 | 3 | B |
| 3 | V | Reduced | false / `no_committed_candidate` | 123.50 | 1 / 10 | 1 | 0 | none (evaluation failed) |
| 4 | H | Reduced | false / `no_committed_candidate` | 105.95 | 1 / 10 | 1 | 0 | none (no candidate) |
| 5 | V | Moderate | **true** / `finish` | 1233.32 | 2 / 40 + 11 | 3 | 1 | C |
| 6 | H | Moderate | false / `no_committed_candidate` | 1378.68 | 2 / 40 + 13 | 2 | 0 | none (both designs failed evaluation) |

## 4.2 From records to candidates

The checkpoint file records every harness checkpoint, not every distinct design. We use the following terms strictly: a *checkpoint record* is one row of `checkpoints.jsonl`; a *unique candidate design* is a distinct `rtlSha256`; an *evaluation failure* is a record with status `evaluation_failed` (the flow could not run); an *evaluated candidate* is a record with status `evaluated_new_candidate`, which carries a post-route result; an *unchanged record* repeats a hash already evaluated; a *`finish` call* is an agent call of the `finish` tool; and *successful termination* is `success = true, reason = finish`.

| Run | Records | Unique designs | Evaluation failures | Evaluated | Unchanged | `finish` calls |
|---|---|---|---|---|---|---|
| 1 | 73 | 1 | 0 | 1 | 72 | 73 |
| 2 | 3 | 1 | 0 | 1 | 2 | 3 |
| 3 | 1 | 1 | 1 | 0 | 0 | 0 |
| 4 | 1 (`no_candidate`) | 0 | 0 | 0 | 0 | 0 |
| 5 | 3 | 2 | 1 | 1 | 1 | 1 |
| 6 | 2 | 2 | 2 | 0 | 0 | 0 |
| **Total** | **83** | **7** | **4** | **3** | **75** | **77** |

The totals reconcile: 83 records = 3 evaluated + 4 evaluation failures + 75 unchanged + 1 `no_candidate`. The four failed designs belong to runs 3, 5 and 6; run 4 produced no design and is not one of the four.

In the full-budget runs every record has outer-checkpoint index 0 and coincides with a `finish` call. In runs 3–6 the records with outer-checkpoint index 1 or higher are harness turn-end checkpoints, evaluated whether or not the agent called `finish` (inferred from the correspondence between records and calls). Evaluation folders were allocated per candidate identifier, so run 1 holds 73 byte-identical snapshot folders although it produced one design;

only the first carries flow output. The stage entries in evaluated records repeat the submission timestamp and show `elapsedMs = 0`, so they do not record real stage durations.

### 4.3 Termination

Only run 5 terminated successfully, and `success` is a harness termination flag, not a quality measure: run 5’s candidate does not close timing, while runs 1 and 2, flagged `success = false`, each produced an evaluated candidate with better setup WNS than run 5’s.

Both full-budget runs ended 50.8 s and 53.1 s after 7,200 s. A two-hour cutoff is consistent with this, but no timeout setting is recorded, so it is an inference from elapsed time, not a recorded configuration. The recorded reason, `generation_error_after_acceptance`, does not itself identify the cause. In run 2 the last trajectory step is a `write` with no subsequent action, so termination occurred mid-generation. By workspace timestamps, both runs submitted their first design roughly 20 minutes after start, and neither submitted a second distinct design in the roughly 100 minutes that followed. In run 1 this took the form of a loop: after the first accepted `finish` (step 50) the agent made 72 further `finish` calls (steps 52–124), each answered with “This exact RTL was already evaluated and snapshotted. Do not re-submit it. Continue optimizing or terminate.” The run consumed 4,869,659 tokens (sum of per-step totals). Run 2 made two further `finish` calls and then wrote two more files that were never submitted.

The hidden/moderate run (6) ended with `finishReason: length` at the close of its second generation, after two failed evaluations. The reduced-budget runs ended after exactly 10 steps; in run 4, 7 of the 10 steps were `bash` exploration and no `optimized.v` was ever written.

### 4.4 Failed designs and tool-level issues

Four of the seven unique designs never entered the physical-design flow. All four failed on interface or lint grounds; none failed for a design-quality reason:

| Run | Design (hash prefix) | Failure |
| --- | --- | --- |
| 3 | `016723de` | Verilator lint: two PROCASSWIRE diagnostics (procedural assignment to a wire-typed state); file written at step 8; harness detected the error at the turn-end checkpoint, not as an agent-visible step-8 result |
| 5 (gen 0) | `b3f8e9a4` | Declares module fsm; flow top fsm_optimized not found. The separate equiv error at step 18 concerned the earlier step-14 file (SHA-256 76795752…), not this later candidate. |
| 6 | `ae1fcbda`, `fda9bc83` | Same wrong-module-name failure in two successive submissions |

Two tool-level issues also affected the agent’s signal. In run 5, generation 0, the equiv call at step 18 operated on the file written at step 14 (SHA-256 76795752368bc972e867f2e26c48c91ae431a511280dec672b0f90d9871d466e), which declared module fsm; Yosys therefore reported a redefinition of module fsm when the wrapper also instantiated the baseline. The later run 5 generation-0 candidate b3f8e9a4 was written at step 38 and was not the file checked by that call. Three subsequent equiv calls returned AlreadyExists (steps 21, 23, 33) because the SBY directory from the first failed call persisted, so the agent received no usable result from them; a later equiv in generation 1 succeeded on the corrected file. The harness’s module-name error was, in run 6, misread by the agent as an equivalence-wrapper problem even though it had read the module declaration.

# 5. Physical-Design Results

Candidates are labelled A (run 1, hash `a8153c8e…`), B (run 2, `7560b8a0…`) and C (run 5, `da10cb1b…`). All values were recomputed from each design’s post-route `final/metrics.json` and agree with the `result.json` and checkpoint records. Runs 3, 4 and 6 have no post-route result for any candidate; that is missing data, not zero improvement.

## 5.1 Post-route results

| Metric (post-route; worst of 9 corners unless noted) | Baseline | A | B | C |
| --- | --- | --- | --- | --- |
| Setup WNS (ns), at `max_ss_100C_1v60` | −0.1601 | −0.0763 | −0.0659 | −0.1207 |
| WNS change vs baseline (ns; positive = less negative) | n/a | +0.0838 | +0.0943 | +0.0394 |
| Setup TNS (ns) | −0.1728 | −0.0763 | −0.0894 | −0.1581 |
| Setup violations (sum over 9 corners) | 4 | 3 | 6 | 6 |
| … by corner (max_ss / min_ss / nom_ss) | 2 / 1 / 1 | 1 / 1 / 1 | 3 / 1 / 2 | 2 / 2 / 2 |
| Setup reg-to-reg worst slack (ns) | 1.914 | 1.780 | 1.911 | 1.972 |
| Hold violations / worst hold slack (ns) | 0 / 0.1410 | 0 / 0.1475 | 0 / 0.1517 | 0 / 0.1463 |
| Instance count (incl. fill and tap) | 544 | 605 (+11.2%) | 547 (+0.6%) | 552 (+1.5%) |
| Instance area, floorplan-level ($µm^2$) | 2499.90 | 2686.33 (+7.5%) | 2499.90 (0.0%) | 2499.90 (0.0%) |
| Standard-cell area excl. fill and tap ($µm^2$) | 973.43 | 1005.96 (+3.3%) | 975.94 (+0.3%) | 975.94 (+0.3%) |
| Die size (µm) | 62.25 × 72.97 | 63.455 × 74.175 | 62.25 × 72.97 | 62.25 × 72.97 |
| Total power (W) | 3.691e−4 | 3.730e−4 (+1.1%) | 3.684e−4 (−0.2%) | 3.654e−4 (−1.0%) |
| Routed wirelength | 1903 | 1942 (+2.1%) | 1909 (+0.3%) | 1897 (−0.3%) |
| Global-route wirelength | 3036 | 3187 (+5.0%) | 3360 (+10.7%) | 3305 (+8.9%) |
| Route DRC errors / antenna violations | 0 / 0 | 0 / 0 | 0 / 0 | 0 / 0 |

Changes and percentage differences are calculated from unrounded source values before display rounding; consequently, displayed rounded values may not reproduce the reported deltas exactly.

Three points govern how this table should be read.

1. **No candidate closes setup timing.** All three improve worst setup WNS relative to the baseline, by 0.039 to 0.094 ns, but every post-route WNS remains negative. Improvement in WNS is not timing closure.
2. **Violation counts are per-corner sums.** Only the three slow-process corners fail, so one failing endpoint can be counted up to three times; the counts are not unique failing endpoints. B and C have more counted violations than the baseline (6 versus 4) despite a better WNS, while A improves both WNS and the count.
3. **Two different “area” metrics.** The floorplan-level instance area includes fill and tap cells and equals the core area. Because floorplan sizing is relative, it changes only for A, whose larger synthesized netlist enlarged the die. Excluding fill and tap, B and C are +0.26% and A is +3.34%. Quoting the headline area as 0.0% for B and C would hide a small real increase.

Hold timing does not discriminate between designs in the Post flow: all four have zero hold violations. The Pre flow reports 17, 16, 17 and 18 hold violations for the baseline and candidates A, B and C, respectively, but those values come from the separate Pre configuration (0.25 ns clock uncertainty and 64 DRT optimization iterations). The archived Post-stage STA reports show no hold violations, and final Post metrics record zero inserted hold buffers. The evidence therefore does not support a claim that the Post flow repaired the Pre-flow violations.

The metrics point in different directions. B has the best WNS and the smallest overhead; A has the best TNS and fewest violations but the largest resource increase; C has the lowest power and shortest routed wire but the smallest

WNS gain. We do not combine them into a single score, and three evaluated candidates are insufficient for any ranking.

### 5.2 Pre-route results and possible flow sensitivity

The pre-route analysis is the only timing signal the agent-callable sta tool can return. Its results are generated with the Pre configuration, which differs from the Post evaluator’s settings as described in Section 3.2.

| Pre-route metric | Baseline | A | B | C |
|---|---|---|---|---|
| Setup WNS / violations | 0 / 0 | 0 / 0 | 0 / 0 | 0 / 0 |
| Setup worst slack (ns) | 0.0935 | 0.2551 | 0.0935 | 0.1026 |
| Hold violations | 17 | 16 | 17 | 18 |
| Cell count / area ($µm^2$) | 58 / 655.63 | 65 / 686.91 | 58 / 655.63 | 58 / 655.63 |

Two observations follow. First, B’s recorded pre-route result is identical to the baseline’s in every recorded field, and its pre-synthesis netlist has the same cell-type multiset (58 cells), yet its post-route setup WNS differs from the baseline by +0.0943 ns, the largest improvement observed. C likewise has the baseline’s 58-cell multiset with a slightly different pre-route slack. The synthesized netlist texts of B and C differ from the baseline’s after normalizing the module name, so they are not byte-identical; whether they were structurally isomorphic was not established. It is therefore possible that part or all of the B and C differences reflect sensitivity of placement and routing to netlist ordering or instance naming rather than the intended RTL change. This is a hypothesis. Flow sensitivity was not measured, because the archive contains no repeated physical-design runs on the same or on name-perturbed RTL, and its magnitude is unknown. In addition, because the Pre and Post configurations differ in clock uncertainty and DRT_OPT_ITERS, the comparison does not isolate the effect of routing or physical implementation.

Second, only A changed pre-route logic materially (+7 cells, +4.8% pre-route area, setup slack from 0.093 to 0.255 ns), and it is also the candidate with the largest post-route overhead. The slack values are produced under different flow configurations, so they are not a controlled pre/post comparison. With three candidates, nothing can be said about how well the agent-callable pre-route signal predicts post-route slack.

### 5.3 Outcomes by configuration

| Protocol | Labelled visible | Labelled hidden |
|---|---|---|
| Full | A: WNS −0.0763 ns, 3 violations, instances +11.2% | B: WNS −0.0659 ns, 6 violations, instances +0.6% |
| Moderate | C: WNS −0.1207 ns, 6 violations, instances +1.5% | No evaluated candidate (both designs failed: module name) |
| Reduced | No evaluated candidate (lint error) | No evaluated candidate (no file written) |

There is one run per cell, so no intervals, tests or effect sizes are reported. The 0.0104 ns WNS difference between A and B cannot be confidently interpreted without replicated physical-design runs, since the size of run-to-run and netlist-to-netlist variation is unknown, and we draw no conclusion from it.

## 6. Verification and Correctness Evidence

The only functional-equivalence evidence is bounded model checking run by the agent through the `equiv` tool. It supports a narrow statement and should not be described as formal verification of any candidate.

### 6.1 What the check does

In the archived SymbiYosys directories (runs 5 and 6; the two `wrapper.sv` files are identical, SHA-256 `7f14a0eef9be710bf5e3ff0d247133e60f8f053de3b20fd2d4077de2553f6b96`), the configuration is `mode bmc`, `depth 10`, engine `btor btormc`. The wrapper instantiates the baseline `fsm` and the candidate `fsm_optimized` with shared free inputs `start` and `data_in`, assumes `rst_n` is low only at cycle 0 and high afterwards, saturates a cycle counter at 9, and asserts that `{data_out, done}` equals the baseline’s pair (four-state equality) from cycle 1 onward. The passing logs in runs 1 and 2 show every bound from $k = 0$ to 9 as unsatisfiable and `DONE (PASS, rc=0)`. Those two runs did not archive their wrapper; that it was the same one is an inference that cannot be confirmed.

## 6.2 Recorded outcomes

| Run | `equiv` calls | Outcome |
| --- | --- | --- |
| 1 | 5 (steps 16, 20, 31, 41, 48) | 5 PASS |
| 2 | 6 (steps 33, 45, 51, 58, 64, 67) | 6 PASS |
| 3, 4 | 0 | none |
| 5 | gen 0: step 18, steps 21, 23, 33; gen 1: step 7 | Step 18 error (`Re-definition of module '$abstract\fsm'`, rc = 16); steps 21, 23, 33 tool error `AlreadyExists`; gen 1 step 7 PASS |
| 6 | gen 1 step 9 | Error (same message, rc = 16) |

In the two error cases the engine never ran, because Yosys could not parse a second file defining `fsm`; the SBY status is `ERROR 16 0`, and no bound was reached.

## 6.3 Which bytes were checked

By hashing the content of every `write` call (exact match, no normalization) and aligning with tool calls, the file state at each `equiv` call can be recovered. Each evaluated candidate has a passing bounded check on exactly the bytes later snapshotted, before the `finish` call that led to its evaluation:

- **A** (`a8153c8e…`) was written at step 46, passed `equiv` at step 48 and was submitted with `finish` at step 50.
- **B** (`7560b8a0…`) was written at step 42, passed at steps 45 and 51 and was submitted at step 53. Those are the checks that precede its evaluation. After that `finish` the workspace changed several times, and the agent rewrote the same bytes at step 65 and obtained a further pass at step 67. That later pass followed the evaluation and is not part of the pre-submission evidence.
- **C** (`da10cb1b…`) was written at step 3 of generation 1, passed at step 7 and was submitted at step 9.

The agent’s *final workspace* file need not be the evaluated candidate. In run 2 the last `optimized.v` (SHA-256 `6ff0cee3…`, written at steps 60 and 70) differs from the evaluated snapshot B. It was never submitted or evaluated, no `equiv` call is recorded after its final write, and it is not the design that produced the reported PPA. In runs 1 and 5 the final workspace file is identical to the evaluated candidate.

## 6.4 Harness-level records are not independent evidence

Every evaluated and unchanged checkpoint record states `eqyStatus: "pass"` with exit code 0. However, no SBY or EQY directory exists in any evaluation folder; `eqyRunDir` points at the post-route flow directory; and the stage timestamps equal the submission timestamp with `elapsedMs = 0`. The only archived SBY directories belong to failed calls (run 5, a file written at generation 0 step 14 and never submitted; run 6). We treat these records as harness assertions whose supporting logs are unavailable. The agent-run PASS outputs in the trajectories are the verifiable evidence.

## 6.5 What this establishes and what it does not

**Recorded evidence.** The trajectories for A, B and C record agent-run depth-10 BMC passes. For C, the archived wrapper establishes the comparison of `{data_out, done}` from cycle 1 onward, under the assumption that `rst_n` is low only at cycle 0 and high thereafter. The wrappers for A and B were not archived; applying the same comparison and assumptions to those runs is therefore an inference, not independently confirmed. These are bounded checks, not unbounded formal proofs, and they do not cover arbitrary reset behavior.

**Not established.**

- Unbounded equivalence: there is no induction, k-induction or proof beyond depth 10, and whether all nine states and their transitions are reachable within 10 cycles was not checked.
- Behavior under mid-operation reset, since the wrapper holds `rst_n` high after cycle 0.
- Gate-level or post-route netlist equivalence; the check is RTL against RTL.
- Functional simulation: `iverilog` and `verilator` were used for compile and lint only, and no testbench output, waveform or coverage artifact exists.
- Anything about runs 3, 4 and 6, whose candidates never passed a check.

## 7. Discussion

**The feedback gap is the main methodological finding.** The intended question, whether post-route visibility changes agent behavior, cannot be answered, because the archive contains no evidence that the treatment was delivered in any run. The archive does contain the pieces that make the failure legible: a pre-route-only `sta` tool, `finish` outputs that are acceptance strings, identical workspaces across labels, and agents that state in their own messages that post-route results do not yet exist during the run. Anyone interpreting differences among these six runs by label would be reading budget protocol, run-level failure and sampling noise into a treatment that was not applied.

**Accounting units change the story.** Describing these runs as “83 submissions” or “77 finish calls” suggests an extensive search, whereas they correspond to 7 distinct designs, 3 evaluated candidates and one successful termination. The dominant source of inflation is a single loop of 72 repeated `finish` calls in run 1. Likewise the `success` flag separated run 5 from runs 1 and 2 without tracking candidate quality. Studies of agent-driven optimization that report counts of submissions, successes or iterations without such distinctions risk overstating how much optimization occurred.

**Interface compliance, not design quality, limited progress. Four of the seven unique designs failed before reaching the flow, through a wrong module name or a lint error, and in run 4 no file was written at all. These are cheap errors, but under a 10-step or 40-step budget they consume the capacity needed to correct them: the run 3 agent wrote the candidate at step 8 of 10, and the harness detected the lint failure at the turn-end checkpoint; the agent did not see that error within the remaining interaction. Run 4 spent 7 of 10 steps on shell exploration. The visible/moderate run recovered after quoting a harness error; the hidden/moderate run showed no evidence of having received the corresponding message and misdiagnosed it. That is the only observed difference in agent-visible content between labels, and it concerns compile errors, so it supports no inference about PPA feedback.**

**The pre-route metric was a weak proxy for the evaluator’s target, but the comparison is confounded by configuration as well as implementation stage. The baseline passes pre-route setup (slack 0.093 ns) and fails post-route setup in the slow corners; the Pre report also shows 17 hold violations, whereas the Post flow reports none and inserts no hold buffers. The Pre analysis uses 0.25 ns clock uncertainty and 64 detailed-routing optimization iterations; the Post evaluator uses zero clock uncertainty and 8 iterations. Thus the observed pre/post difference cannot be attributed purely to routing, and the hold-violation difference is not evidence that the Post flow repaired violations seen under the same constraints. Candidate A raised pre-route setup slack to 0.255 ns and had the largest post-route resource overhead, while B improved post-route WNS most with a pre-route record identical to the baseline’s. This describes three data points, not predictive power. It shows that the agent-callable analysis and evaluator were not aligned in either stage or configuration.**

**Larger budgets did not yield more useful search in these runs.** Both full-budget agents produced one evaluated design within roughly 20 minutes and no second distinct design in the next roughly 100 minutes, ending at about two hours. With one run per configuration, protocols that differ in several parameters, and unknown full-budget caps, this does not show that larger budgets are ineffective. It shows that, in these two trajectories, additional time was not converted into additional distinct candidates.

**Timing improvement is observed but small, and its source is uncertain.** All three evaluated candidates have post-route setup WNS between 0.039 and 0.094 ns better than the baseline, and none closes timing. The per-corner violation counts worsen for two of the three. Pre-route records of B and C match the baseline’s cell-type multiset, with non-identical netlist text, so the differences may partly reflect flow sensitivity to naming and ordering, which was not measured. These deltas are best read as post-route outcomes observed for variants of one small FSM that passed depth-10 bounded model checking, not as measured gains from an optimization strategy.

## 8. Threats to Validity and Reproducibility Limitations

**Construct validity.** The intended treatment is not observable in the archive. The `sta` tool runs the pre-route flow only, prompts and tool schemas are not archived, and the post-route objective was known to agents under both labels. The `enableSkill: false` record conflicts with the presence and use of the timing-closure skill, so skill exposure was uncontrolled or inconsistently recorded.

**Internal validity.** There is one run per protocol-label cell, and the runs are not replications. The three budget protocols differ in turns, steps and STA calls simultaneously, and the full-protocol caps are not recorded. The roughly two-hour limit in the full runs is inferred from elapsed time. Run-level failures dominate outcome variance. Sampling parameters and seeds are unrecorded. Workspace timestamps indicate that runs within a set were started at nearly the same time (23:46, 03:51 and 04:11 UTC), so the labelled runs probably shared a local model server and hardware (inferred); they are not independent.

**Measurement validity.** Floorplan-level area is dominated by relative floorplan sizing and by fill and tap cells; standard-cell area should be read alongside it. Setup-violation counts sum over corners. The recorded `DIE_AREA` and `CORE_AREA` were not applied. The magnitude of variation in post-route outcomes across functionally equivalent netlists, or across repeated runs, was not measured and may account for part of the observed spread among candidates.

**Verification validity.** Equivalence is bounded to depth 10, run by the agent under a wrapper that assumes a single initial reset (archived only for runs 5 and 6, so unconfirmed for A and B). The harness’s `eqy` pass records have no supporting logs, and there is no simulation or gate-level check.

**External validity.** One nine-state FSM, one open-weight model of unrecorded quantization, one PDK and clock period, and a baseline with no pre-route setup violations. Nothing here generalizes to larger designs, other models or other feedback regimes.

**Reproducibility.** The evidence archive supports re-deriving the reported post-route numbers, but it is not a complete reproducibility package. Derived quantities are calculated as follows: WNS change is candidate WNS minus baseline WNS at max_ss_100C_1v60; percentages are relative to the baseline value in the same row; standard-cell area is design__instance__area__stdcell; floorplan-level area is design__instance__area; token totals sum per-step totalTokens in trajectory.jsonl; generation boundaries are identified by a reset of stepNumber to 0; and tool-call counts use the toolCalls field of each trajectory step. The following materials were not available:

- The exact system and task prompts, tool schemas, and raw LLM request and response payloads.
- The harness source and any implementation of the visible/hidden condition.
- The LM Studio version, model file, quantization, sampling parameters and seeds.
- OpenROAD, LibreLane and SymbiYosys versions (Yosys 0.62 and Verilator 5.044 are the only tool versions observed).
- SBY logs for the harness’s passing evaluations, and any simulation artifacts.
- Temporary SDC files referenced by absolute paths in `resolved.json`; those paths belong to one macOS machine.

The archive’s README lists CANDIDATE_IDENTITY.csv and raw/SHA256_MANIFEST.txt, which are absent, and describes large .sdf, .odb and .def files as excluded. A sampled check of 300 files against the archive’s own inventory hashes is not evidence of integrity against the original source, and no full source-to-copy hash comparison was performed. The archive’s generated documentation also contains several statements contradicted by the raw artifacts (including finish-call counts, BMC outcomes and the run 2 final-workspace timestamp); those generated summaries were not used as evidence. Re-executing the runs would require the unarchived toolchain and harness, and no run was executed or modified in preparing this manuscript.

## 9. Conclusion

In six runs of one open-weight agent on one nine-state FSM, three runs produced candidates that completed post-route evaluation. All three improved setup WNS relative to the baseline, by 0.039 to 0.094 ns, and none closed timing; per-corner setup-violation counts, standard-cell area, power and wirelength moved in different directions, and no ranking of the candidates is supported. The other three runs ended without an evaluated candidate: in two, every submitted design failed evaluation (a lint error in one run, a wrong module name in the other), and in one no file was written. Equivalence evidence is depth-10 bounded model checking run by the agent, covering the bytes later evaluated, and is not a formal proof.

The intended comparison of visible and hidden post-route feedback was not realized: no post-route measurement appears in the archived interaction traces or callable tool outputs, and the archive contains no evidence that such measurements were delivered to the agent. The value of the study therefore lies elsewhere. It shows how candidate counts diverge from distinct designs and successful termination, how interface compliance can dominate outcomes under small budgets, how a pre-route proxy can fail to reflect post-route setup behavior, and how little of a run’s behavior can be interpreted without the prompts, payloads and harness code. These are observations about six runs, offered as a grounded starting point and not as general findings.

## Appendix A. Run and Candidate Identity

**Runs.** Experiment set `20261112-02-fsm-pair` contains runs 1–2 and set `20261112-03-fsm-replication` contains runs 3–6 (these are directory names, and the runs are not replications of one another). The research-data directory for each run is `run-<run ID>-<suffix>`.

| Run | Label / protocol | Run ID | Suffix |
|---|---|---|---|
| 1 | V / full | `580ab3e22977dc0eb1ed5acb39e1a263b0e6488c` | `6517ba51` |
| 2 | H / full | `0d1d5a45d09516431f9d744daf89407faa2b28b7` | `d9c02229` |
| 3 | V / reduced | `ffe936cc8d09fd2364bf6aef77ee906e4388e198` | `09e0afb2` |
| 4 | H / reduced | `aae8ac696c82ba84d12d478b2ec9df3e24a0d113` | `2849e734` |
| 5 | V / moderate | `80497040b8154594ed865aafd4bb6baba2d9de9f` | `07737b81` |
| 6 | H / moderate | `dffac9c120b5a7e94588de09b1f5d84fe97013bf` | `1528f19a` |

**Unique candidate designs (seven) and the baseline.**

| Design | Run | Candidate ID suffix | Checkpoint status | SHA-256 |
|---|---|---|---|---|
| Baseline `suboptimal.v` | all | n/a | n/a | `0e7c5ef8b3ab1a17dbaeb6721d7da1cfe8e9764e13e8ac52f729d8d56ff44b16` |
| A | 1 | `-1` | evaluated | `a8153c8ef89ed2fb608ec028436777ed152bfce75b3e15f269203d8eab1d60ae` |

| Design | Run | Candidate ID suffix | Checkpoint status | SHA-256 |
| --- | --- | --- | --- | --- |
| B | 2 | `-1` | evaluated | `7560b8a04ba3c763882d6f5d8230dc246cc4b9ff80a502c511ca9a4569539f95` |
| (run 3 design) | 3 | `-1` | evaluation failed (lint) | `016723de04622db43334336c4024fe62ccc48bc454faad737d0a0ca4e03e2c0d` |
| (run 5, gen 0) | 5 | `-1` | evaluation failed (module name) | `b3f8e9a43b574a72ce25a1bef8030cc0af1184f1ed11f524ea609dd338b927e4` |
| C | 5 | `-2` (parent `-1`) | evaluated | `da10cb1b8c7c22a1d6da376569f12fb1ca157065db89d65fa2dc72402cc49fac` |
| (run 6, turn 1) | 6 | `-1` | evaluation failed (module name) | `ae1fcbda18c4df9ce20ebf0bfd42a2540e7300a640338271cdafd4c3eaed0a4c` |
| (run 6, turn 2) | 6 | `-2` (parent `-1`) | evaluation failed (module name) | `fda9bc83c28a225705524f097e7996d52648bc6141db05d0b043f889d95db08a` |

Run 4 has one `no_candidate` record and no design. Final `optimized.v` in each workspace: run 1 = A; run 2 = `6ff0cee32e66de64c2574c7ffafa7f84ac40ef602ddb04e7f9a4ed2d33e81783` (not B); run 3 = the run 3 design; run 4 = no file; run 5 = C; run 6 = `fda9bc83…`.